\documentclass[journal]{IEEEtran}
\usepackage[T1]{fontenc}
\usepackage[utf8]{inputenc}
\usepackage{cite}
\usepackage{amsmath,amssymb,amsfonts}
\usepackage{booktabs}
\usepackage{array}
\usepackage{tikz}
\usetikzlibrary{positioning,arrows.meta}
\usepackage{pgfplots}
\pgfplotsset{compat=1.16}
\usepackage{url}
\usepackage[hidelinks]{hyperref}
\definecolor{cA}{RGB}{0,114,178}
\definecolor{cB}{RGB}{213,94,0}
\definecolor{cC}{RGB}{90,90,90}
\pgfplotsset{paperplot/.style={width=\columnwidth, height=5.1cm,
  grid=major, grid style={gray!20}, tick label style={font=\footnotesize},
  label style={font=\footnotesize}, legend style={font=\scriptsize, draw=gray!50, cells={anchor=west}},
  axis line style={gray!70}}}

\begin{document}
\bstctlcite{IEEEexample:BSTcontrol}

\title{When CTC With Shallow N-Gram Fusion Outscores TDT: A Case Study in Vietnamese Speech Recognition}

\author{Mohit~Srivastava, Debrup~Paul, Anupam~Purwar$^{*}$, Pranav~Wadhwa, and Alok~Kumar%
\thanks{Mohit Srivastava and Pranav Wadhwa are with OneByZero Engineering. Debrup Paul, Anupam Purwar and Alok Kumar are with OneByZero AI.}%
\thanks{$^{*}$Corresponding author: Anupam Purwar, Head of Applied AI, OneByZero AI (e-mail: anupam.aiml@gmail.com).}}

\markboth{}%
{Srivastava \MakeLowercase{\textit{et al.}}: CTC With Shallow N-Gram Fusion}

\maketitle

\begin{abstract}
Hybrid speech recognizers carry a transducer head and an auxiliary CTC head on one encoder. The head is often chosen by greedy accuracy. This case study shows one system where that choice changes once a language model (LM) is added. We fine-tune a 1.1B parameter Parakeet TDT-CTC model for Vietnamese and decode one checkpoint on 33,256 test clips. Greedy TDT gives 12.45\% word error rate (WER) and greedy CTC gives 15.20\%. With a small 5-gram LM, shallow fusion and a length bonus, CTC reaches 10.38\%. The advantage over greedy TDT does not hinge on fine tuning: 10 of the 11 fused settings we tried on a 3,000-clip subset beat it. We do not claim that CTC is the better head in general. CTC had a beam search, while our TDT fusion was greedy and let the LM swap tokens but not add or remove them. It gave no useful gain. We also show why the bonus matters. Without it, WER improves while character error rate can get worse than greedy. The LM holds only Vietnamese text, so it raises English WER from 6.55\% to 16.15\%, as expected. We derive a simple rule for when such an LM pays off in mixed traffic. The grid used test clips, and 3.9\% of the test clips share a sentence with the LM text. We bound the effect of this overlap and fix a protocol for the tests that remain.
\end{abstract}


\section{Introduction}
\IEEEPARstart{M}{any} recent speech recognizers are hybrids. One encoder feeds a transducer head and an auxiliary connectionist temporal classification (CTC) head. The CTC head is often treated as a training aid. At inference, the transducer is the default, because it is usually the more accurate head under greedy decoding. The choice matters beyond the transcript. In a cascaded voice agent, an early error can spread to later stages, which is why FOCAL \cite{purwar2026focal} measures errors component by component.

This default hides a choice. The two heads differ in what they already know about language. A transducer has a prediction network that sees past labels \cite{graves2012rnnt}. A CTC head has no such component \cite{graves2006ctc}. An external language model (LM) can therefore help one head far more than the other. The better greedy head need not be the better choice once an LM is added.

We report a case study on Vietnamese. We adapt an English model, Parakeet TDT-CTC 1.1B \cite{parakeet2024card}, and decode it in four ways. The two heads did not get equal tuning. CTC fusion used a beam search, swept over an LM weight and a length bonus. TDT fusion was greedy and swept over the LM weight only. The study can therefore show that fused CTC beats greedy TDT in this system. It cannot rank the two heads under equally good fusion.

The contributions of this paper are:
\begin{enumerate}
\item A comparison of greedy TDT, greedy CTC and LM-fused CTC on 33,256 Vietnamese clips, all from one checkpoint.
\item A grid over LM weight and length bonus. It shows that the two must be tuned together, and that character error rate (CER) exposes a failure that word error rate (WER) hides.
\item A check that the advantage over greedy TDT holds for almost all the fusion weights we tried, and a bound on the effect of text overlap.
\item A break-even rule for using a single-language LM on mixed-language traffic.
\item An explicit list of what is not shown, with a fixed protocol for the missing tests.
\end{enumerate}

\section{Related Work}
\subsection{Hybrid Models and Adaptation}
The token-and-duration transducer (TDT) predicts a token and the number of frames it covers, so it can skip frames \cite{xu2023tdt}. The model we adapt pairs a TDT head and a CTC head on a FastConformer encoder \cite{rekesh2023fastconformer}. Low-rank adaptation (LoRA) trains small matrices next to frozen weights \cite{hu2021lora}. We use it as a first stage before full fine-tuning. LoRA has also been used on the synthesis side. Purwar and Choudhary \cite{purwar2026tts} adapted an LLM-based text-to-speech model with it, and found that the gains depend strongly on how varied the training audio is.

\subsection{Language Model Fusion}
Shallow fusion adds a weighted LM score during beam search. First-pass CTC decoding with an LM and an insertion bonus was shown by Hannun \textit{et al.} \cite{hannun2014firstpass} and used in Deep Speech \cite{hannun2014deepspeech}. Kannan \textit{et al.} \cite{kannan2017analysis} studied shallow fusion for attention models. Toshniwal \textit{et al.} \cite{toshniwal2018comparison} found it a strong choice among several fusion methods.

End-to-end models with label history learn an internal LM from their transcripts. Adding an external LM on top counts part of the language prior twice. The density ratio method \cite{mcdermott2020density} and internal LM estimation \cite{meng2020ilme} correct for this by subtracting a source LM score.

Recent work makes n-gram fusion fast on GPUs for CTC and transducer models \cite{bataev2025ngpulm}. Grigoryan \textit{et al.} \cite{grigoryan2025beam} improved transducer beam search and reported LM gains for TDT as well, larger on new domains than in domain. They note that standard fusion applies the LM to non-blank tokens only, and they rescore the blank so that deletions do not grow with the LM weight. They also tune on development sets. Our TDT runs use the standard blank handling, and we did not tune on development data. We return to this in Section~\ref{sec:disc}.

\subsection{Length Bias}
Sequence scores favor short outputs, since each token adds a negative log probability. Murray and Chiang \cite{murray2018length} showed that a simple per-word reward corrects this in machine translation. The length bonus in speech decoding plays the same role.

\subsection{Vietnamese Speech Recognition}
VIVOS \cite{luong2016vivos} is an early open Vietnamese corpus. PhoWhisper \cite{le2024phowhisper} fine-tunes Whisper on 844 hours of Vietnamese. We do not compare WER with these systems, because the test sets differ.

\section{Data and Model}
\subsection{Data}
Training uses 581.6 hours of Vietnamese and English speech. The Vietnamese part covers VLSP/VinAI, FOSD, InfoRe, VIVOS \cite{luong2016vivos}, FLEURS \cite{conneau2022fleurs}, VAIS1000, Common Voice \cite{ardila2019commonvoice}, LSVSC \cite{tran2024lsvsc} and VietMed \cite{leduc2024vietmed}. No pseudo-labelled clips are in the training or test manifests. The English part comes from People's Speech \cite{galvez2021peoples}. Table~\ref{tab:data} gives the sets used in this paper. Appendix~\ref{app:data} has clip counts and split statistics.

Clips are split 85/5/10 by a seeded hash of the audio path. No audio file is in both training and test. The split is not disjoint by sentence, and the manifests hold no speaker labels. Section~\ref{sec:overlap} measures the sentence overlap.

\begin{table}[!t]
\caption{Evaluation Data and Scoring}
\label{tab:data}
\centering
\footnotesize
\begin{tabular}{@{}>{\raggedright\arraybackslash}p{2.35cm}>{\raggedright\arraybackslash}p{5.75cm}@{}}
\toprule
Item & Value \\
\midrule
Vietnamese test & 33,256 clips: 11,067 from the earlier test set, 17,795 InfoRe-2, 3,884 LSVSC, 281 VietMed, 229 Common Voice \\
Grid subset & 3,000 clips drawn at random from the Vietnamese test set (seed 42), 4.32 h \\
English test & 5,220 clips, 19.9 h \\
Earlier test set & 11,067 Vietnamese clips, 17.1 h. Used alone only in Table~\ref{tab:lmbuild} \\
Audio & 16 kHz, native-speaker Vietnamese and wideband English \\
Scoring & WER and CER with jiwer after one shared text normalizer. Diacritics are kept \\
\bottomrule
\end{tabular}
\end{table}

\subsection{New Vocabulary and New Heads}
The base model has 1,024 English SentencePiece tokens \cite{kudo2018sentencepiece}. We keep their ids and append 563 Vietnamese tokens, for 1,587 in total.

The change of vocabulary rebuilds both heads. The TDT prediction network (embedding and LSTM), the joint network and the CTC layer all start from random weights. No weights are copied back from the English heads. Only the encoder keeps its pretrained weights. Everything the heads know, in both languages, thus comes from our training data. This also means that the internal LM of the TDT head has seen no text beyond our transcripts.

\subsection{Training}
Training runs in NeMo \cite{kuchaiev2019nemo} in two stages. Table~\ref{tab:train} lists the settings, and Appendix~\ref{app:train} shows the learning curve. The first stage uses LoRA on eight linear layers in each encoder block: the query, key, value and output projections, and the four feed-forward layers. This gives 336 adapted layers. The adapters start at zero, so the encoder starts out identical to the base encoder.

In the second stage, the adapters are merged into the weights and all 1.1B parameters are trained. The learning rate is kept low, because the starting point already transcribes Vietnamese. This stage uses AdamW with weight decay $10^{-3}$, betas of 0.9 and 0.98, gradient clipping at 1.0 and a CTC loss weight of 0.3.

All decoding results below use one checkpoint. It is a snapshot from step 17,349 of 20,484, copied after about 3.4 epochs while training was still running. The heads and decoders are therefore compared on identical encoder weights.

\begin{table}[!t]
\caption{Training Settings}
\label{tab:train}
\centering
\footnotesize
\begin{tabular}{@{}>{\raggedright\arraybackslash}p{1.75cm}>{\raggedright\arraybackslash}p{3.0cm}>{\raggedright\arraybackslash}p{3.0cm}@{}}
\toprule
Setting & Stage 1: LoRA & Stage 2: full \\
\midrule
Start & Base encoder, new random heads & Stage 1, adapters merged \\
Trained & Adapters, TDT decoder, joint, CTC head. Top 6 encoder layers after step 10,500 & All 1.1B weights \\
LoRA & Rank 32, scale 32, dropout 0.05 & None \\
Data & 318 h & 581.6 h, 327,734 clips \\
Learning rate & $3\times10^{-4}$, then $5\times10^{-5}$ after step 10,500 & $3\times10^{-5}$, cosine to $10^{-6}$, 500 warmup steps \\
Global batch & 40 (5 GPUs) & 64 (4 GPUs) \\
Steps & 28,000 & 20,484 (4 epochs) \\
\bottomrule
\end{tabular}
\end{table}

Earlier systems in this project were trained on 318 hours. They differ from the final one in size, data, adapters and test set, so we do not compare against them.

\section{Decoding Method}
\subsection{Decode Paths}
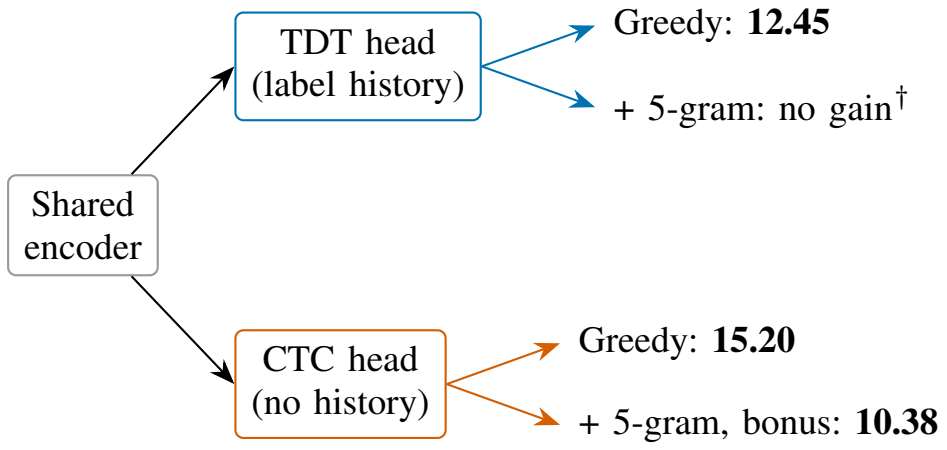
\begin{figure}[!t]
\centering
\begin{tikzpicture}[font=\scriptsize, >=Stealth,
 b/.style={draw=gray!80, rounded corners=1.5pt, align=center, minimum height=0.62cm, inner sep=3pt},
 r/.style={align=left, anchor=west}]
\node[b] (enc) {Shared\\encoder};
\node[b, draw=cA, above right=0.35cm and 0.5cm of enc] (tdt) {TDT head\\(label history)};
\node[b, draw=cB, below right=0.35cm and 0.5cm of enc] (ctc) {CTC head\\(no history)};
\node[r] (t1) at ([xshift=0.75cm,yshift=0.27cm]tdt.east) {Greedy: \textbf{12.45}};
\node[r] (t2) at ([xshift=0.75cm,yshift=-0.27cm]tdt.east) {+ 5-gram: no gain$^{\dagger}$};
\node[r] (c1) at ([xshift=0.75cm,yshift=0.27cm]ctc.east) {Greedy: \textbf{15.20}};
\node[r] (c2) at ([xshift=0.75cm,yshift=-0.27cm]ctc.east) {+ 5-gram, bonus: \textbf{10.38}};
\draw[->] (enc) -- (tdt.west); \draw[->] (enc) -- (ctc.west);
\draw[->,cA] (tdt.east) -- (t1.west); \draw[->,cA] (tdt.east) -- (t2.west);
\draw[->,cB] (ctc.east) -- (c1.west); \draw[->,cB] (ctc.east) -- (c2.west);
\end{tikzpicture}
\caption{The four decode paths and their Vietnamese test WER (\%). $^{\dagger}$Measured on the 3,000-clip subset only.}
\label{fig:paths}
\end{figure}

Fig.~\ref{fig:paths} shows the four paths. Greedy CTC takes the best label per frame, then collapses repeats and blanks. Greedy TDT walks the joint network, conditioned on past labels. The other two paths add an n-gram LM to each head.

\subsection{Fusion Score}
For audio $X$ and a token sequence $W$ of length $|W|$, the CTC beam search ranks hypotheses by
\begin{equation}
s(W) = \log P_{\mathrm{CTC}}(W \mid X) + \alpha \log P_{\mathrm{LM}}(W) + \beta\,|W| .
\label{eq:fusion}
\end{equation}
Here $\alpha$ is the LM weight and $\beta$ is the length bonus. The LM term is negative for each token, so $\alpha$ alone favors short outputs. The bonus offsets this. 

A calibrated score for a head with label history would also remove its internal prior:
\begin{equation}
\begin{split}
s_{\mathrm{T}}(W) = {}& \log P_{\mathrm{TDT}}(W \mid X) + \alpha \log P_{\mathrm{LM}}(W) \\
& - \gamma \log P_{\mathrm{ILM}}(W) + \beta\,|W| .
\end{split}
\label{eq:ilm}
\end{equation}
$P_{\mathrm{ILM}}$ is an estimate of the internal LM, as in \cite{mcdermott2020density,meng2020ilme}. Our TDT runs are the special case $\gamma=0$ and $\beta=0$, searched greedily. We call this \textit{uncalibrated} fusion.

The TDT decoder works in two steps. The model first decides between blank and non-blank from its own scores. Only if it emits a token does the LM score, times $\alpha$, enter the choice of which token. The LM can therefore swap a token, but it cannot directly add or remove one. A constant bonus per token would change nothing in this decoder, because it is the same for every candidate token. A length bonus for TDT needs a search that lets the LM and the bonus act on the blank decision.

\subsection{Language Models}
All LMs are unpruned 5-grams built with KenLM \cite{heafield2011kenlm,heafield2013scalable} over the 1,587 acoustic model tokens. A 5-gram context spans about two Vietnamese words. The main LM is trained on 95,129 Vietnamese training transcripts (2.79M tokens). It contains no English and takes 40 MiB in binary form. The same transcripts supervised the acoustic model, so the LM adds no new text to the system. They predate the added corpora (InfoRe-2, LSVSC, VietMed and Common Voice), so no text from those is in this LM.

\subsection{Tuning Protocol and Its Limits}
All grids run on the 3,000-clip subset. The CTC grid uses beam 8. The TDT grid uses greedy search. Selected settings are then run on all 33,256 clips (Appendix~\ref{app:recipe}). The subset is part of the test set, so the headline setting was chosen with some test data. This was a mistake, since validation clips were available. Section~\ref{sec:subset} asks how much of the result depends on it.

The evaluation scripts stored only pooled scores, so we cannot give bootstrap intervals. We give a worst case instead. We assume 17.6 words per clip, the mean for Vietnamese lines in a related transcript corpus, and equal clip lengths. If words erred independently, the standard error of a difference between two systems would be about 0.06 points on the full set and 0.20 on the subset. Words in one clip do not err independently. In the worst case, all words in a clip are right or wrong together. The variance then grows by a factor of 17.6. The 95\% half-widths become about 0.5 points on the full set and 1.6 points on the subset. This ignores the pairing of systems, which would narrow the interval. It also ignores shared speakers, which could widen it and cannot be checked without speaker labels.

\section{Results}
\subsection{Fused CTC Against Greedy TDT}
Table~\ref{tab:main} holds the main result. Under greedy decoding, TDT leads CTC by 2.75 points. With the LM and a tuned bonus, CTC drops from 15.20\% to 10.38\%. This is a relative reduction of 31.7\%. It is the joint effect of beam search, LM and bonus, because CTC beam search without an LM was not measured. The fused CTC path is then 2.07 points better than greedy TDT, or 16.6\% in relative terms. CER moves the same way, from 6.84\% to 5.81\%. The WER gap is about four times the worst-case half-width of 0.5 points. Shared speakers would have to inflate the variance about 18 times more to hide it.

The gain is cheap in batch decoding. The full Vietnamese test set takes about 23 minutes on one H200 GPU, both for greedy CTC and for the fused beam. Raising the beam from 8 to 16 gained 0.15 points for about twice the decoding time.

\begin{table}[!t]
\caption{Full Test-Set Results, Same Checkpoint (\%)}
\label{tab:main}
\centering
\footnotesize
\setlength{\tabcolsep}{4.5pt}
\begin{tabular}{@{}lcccc@{}}
\toprule
 & \multicolumn{2}{c}{Vietnamese} & \multicolumn{2}{c}{English} \\
\cmidrule(lr){2-3}\cmidrule(l){4-5}
Head and decoding & WER & CER & WER & CER \\
\midrule
TDT greedy & 12.45 & 6.84 & 6.57 & 3.37 \\
CTC greedy & 15.20 & 7.64 & \textbf{6.55} & \textbf{3.27} \\
CTC + LM, $\alpha=0.5$, $\beta=1.0$ & 10.80 & 6.51 & 16.15 & 11.52 \\
CTC + LM, $\alpha=0.5$, $\beta=2.5$ & \textbf{10.38} & \textbf{5.81} & n/a & n/a \\
\bottomrule
\multicolumn{5}{@{}p{8.2cm}@{}}{\scriptsize Vietnamese: 33,256 clips. English: 5,220 clips. n/a: not run. Beam size is 8 for both fused rows.}
\end{tabular}
\end{table}

\subsection{The Length Bonus Is Not Optional}
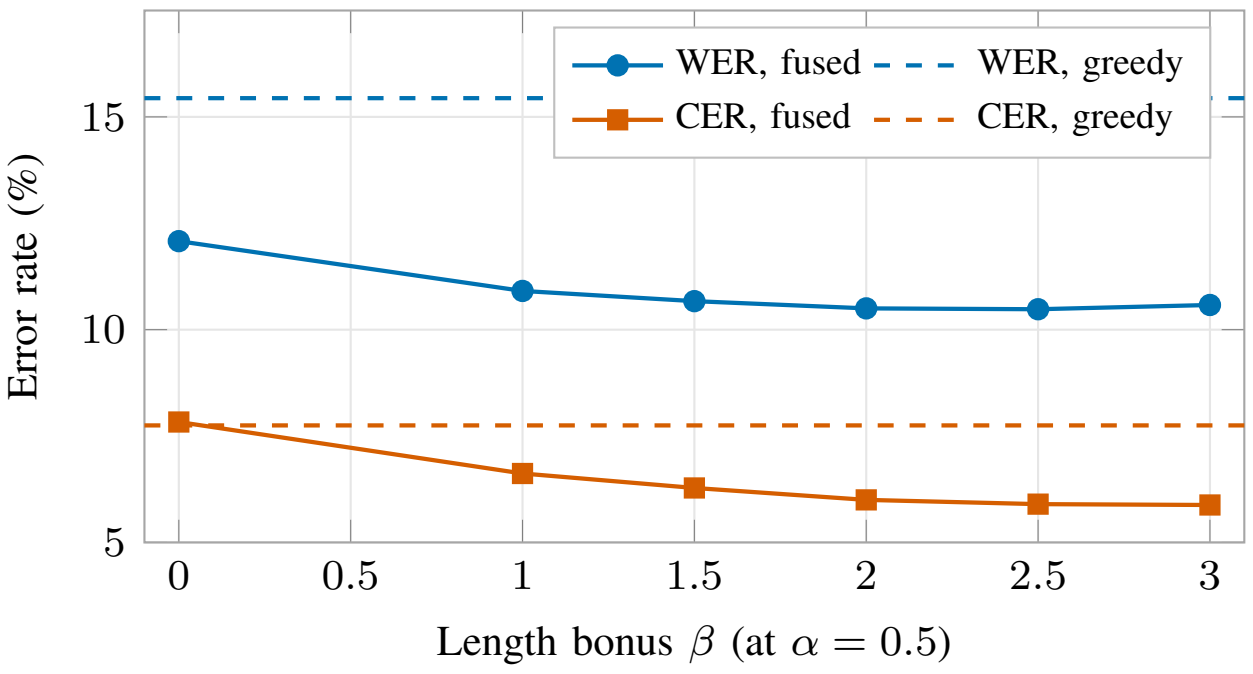
\begin{figure}[!t]
\centering
\begin{tikzpicture}
\begin{axis}[paperplot, xlabel={Length bonus $\beta$ (at $\alpha=0.5$)}, ylabel={Error rate (\%)},
 xmin=-0.1, xmax=3.1, ymin=5, ymax=17.5, legend columns=2, legend pos=north east]
\addplot[cA, thick, mark=*, mark size=1.7pt] coordinates {(0,12.08)(1,10.91)(1.5,10.67)(2,10.50)(2.5,10.48)(3,10.58)};
\addlegendentry{WER, fused}
\addplot[cA, dashed, thick] coordinates {(-0.1,15.44)(3.1,15.44)};
\addlegendentry{WER, greedy}
\addplot[cB, thick, mark=square*, mark size=1.6pt] coordinates {(0,7.83)(1,6.62)(1.5,6.28)(2,6.00)(2.5,5.90)(3,5.88)};
\addlegendentry{CER, fused}
\addplot[cB, dashed, thick] coordinates {(-0.1,7.75)(3.1,7.75)};
\addlegendentry{CER, greedy}
\end{axis}
\end{tikzpicture}
\caption{Effect of the length bonus on the CTC head (3,000 clips, beam 8). At $\beta=0$, WER is far below greedy but CER is not.}
\label{fig:beta}
\end{figure}

Table~\ref{tab:grid} gives the CTC grid. Fig.~\ref{fig:beta} shows the slice at $\alpha=0.5$. Raising $\beta$ from 0 to 2.5 lowers WER by 1.60 points. The curve turns up again at $\beta=3.0$, though only by 0.10 points.

The two metrics disagree at $\beta=0$. WER is 12.08\%, well below the greedy 15.44\%. CER is 7.83\%, slightly above the greedy 7.75\%. At $\alpha=0.8$ the gap is stark: WER still beats greedy, while CER rises to 11.01\%. This pattern fits a decoder that drops tokens, but it is not direct evidence. The logs do not split errors into substitutions, deletions and insertions (S/D/I). Section~\ref{sec:ratio} looks at the evidence we do have.

The weights also interact. With $\beta=0$, moving $\alpha$ from 0.3 to 0.5 makes WER worse. With $\beta=1.0$, the same move makes it better. Tuning $\alpha$ with the bonus fixed near zero would thus select a weaker LM weight. Near the optimum the surface is flat. Four settings lie between 10.48\% and 10.58\%. The subset cannot separate them.

\begin{table}[!t]
\caption{CTC Fusion Grid on the 3,000-Clip Subset, Beam 8 (\%)}
\label{tab:grid}
\centering
\footnotesize
\begin{tabular}{@{}cccc@{\hspace{0.9cm}}cccc@{}}
\toprule
$\alpha$ & $\beta$ & WER & CER & $\alpha$ & $\beta$ & WER & CER \\
\midrule
\multicolumn{2}{@{}l}{Greedy} & 15.44 & 7.75 & 0.5 & 1.5 & 10.67 & 6.28 \\
0.3 & 0.0 & 11.71 & 6.92 & 0.5 & 2.0 & 10.50 & 6.00 \\
0.3 & 1.0 & 11.10 & 6.25 & 0.5 & 2.5 & \textbf{10.48} & 5.90 \\
0.4 & 2.0 & 10.64 & 5.95 & 0.5 & 3.0 & 10.58 & \textbf{5.88} \\
0.5 & 0.0 & 12.08 & 7.83 & 0.6 & 2.5 & \textbf{10.48} & 6.02 \\
0.5 & 1.0 & 10.91 & 6.62 & 0.8 & 0.0 & 14.69 & 11.01 \\
\bottomrule
\end{tabular}
\end{table}

\subsection{Error Profile Without S/D/I Counts}
\label{sec:ratio}
Table~\ref{tab:ratio} divides CER by WER. The ratio roughly tracks how much of a word is wrong when a word is wrong. A wrong tone mark costs one character. A dropped word costs all of its characters.

For CTC, the ratio climbs from 0.50 to 0.75 as $\alpha$ grows with no bonus, and falls again when the bonus is added. English under the Vietnamese LM shows the same rise. TDT stays at 0.55 at every LM weight, even where its WER gets worse. This fits the decoders. The CTC beam search can drop tokens when the LM is strong. The greedy TDT fusion can only swap them, so a flat ratio is what we would expect.

The ratio has a blind spot. An LM that repairs only light errors also raises it. The stronger sign is at $\alpha=0.8$, where the absolute CER rises by 3.26 points over greedy. Only direct counts can settle the cause.

\begin{table}[!t]
\caption{CER Divided by WER}
\label{tab:ratio}
\centering
\footnotesize
\begin{tabular}{@{}lccc@{}}
\toprule
Setting & WER & CER & Ratio \\
\midrule
CTC greedy & 15.44 & 7.75 & 0.50 \\
CTC + LM, $\alpha=0.3$, $\beta=0$ & 11.71 & 6.92 & 0.59 \\
CTC + LM, $\alpha=0.5$, $\beta=0$ & 12.08 & 7.83 & 0.65 \\
CTC + LM, $\alpha=0.8$, $\beta=0$ & 14.69 & 11.01 & 0.75 \\
CTC + LM, $\alpha=0.5$, $\beta=2.5$ & 10.48 & 5.90 & 0.56 \\
\addlinespace
TDT greedy & 12.53 & 6.95 & 0.55 \\
TDT + LM, $\alpha=0.5$ & 13.36 & 7.40 & 0.55 \\
\addlinespace
English, CTC greedy & 6.55 & 3.27 & 0.50 \\
English, CTC + LM, $\alpha=0.5$, $\beta=1.0$ & 16.15 & 11.52 & 0.71 \\
\bottomrule
\multicolumn{4}{@{}p{7.4cm}@{}}{\scriptsize Vietnamese rows: 3,000-clip subset. English rows: 5,220 clips. WER and CER in \%.}
\end{tabular}
\end{table}

\subsection{Uncalibrated Fusion Does Not Help the TDT Head}
Table~\ref{tab:tdt} gives the TDT grid. The best point is 0.07 points below greedy, which the subset cannot separate from zero. From $\alpha=0.05$ onward, WER only rises.

This is not a fair contest between the heads. CTC had a beam of 8 and two tuned weights. TDT had greedy search and one weight, and its LM could not change how many tokens were emitted. Dropping the bonus on both sides removes one difference. At $\alpha=0.3$ and no bonus, CTC gains 3.73 points over its greedy result while TDT loses 0.08. The bonus alone thus does not explain the gap, but the search may. The result says that greedy shallow fusion did not help TDT. It does not say that an LM cannot help a transducer.

\begin{table}[!t]
\caption{TDT Head With the Same LM, 3,000-Clip Subset (\%)}
\label{tab:tdt}
\centering
\footnotesize
\setlength{\tabcolsep}{5pt}
\begin{tabular}{@{}lcccccc@{}}
\toprule
$\alpha$ & 0 & 0.05 & 0.10 & 0.20 & 0.30 & 0.50 \\
\midrule
WER & 12.53 & \textbf{12.46} & 12.47 & 12.49 & 12.61 & 13.36 \\
CER & 6.95 & \textbf{6.93} & 6.96 & 6.96 & 7.00 & 7.40 \\
\bottomrule
\end{tabular}
\end{table}

\subsection{Does the Result Depend on Tuning With Test Clips?}
\label{sec:subset}
The clean remedy is to tune on validation data and run again. Until then, we can ask whether the choice of weights matters for the comparison with greedy TDT. It hardly does. Of the 11 fused CTC settings in Table~\ref{tab:grid}, 10 have a lower WER than greedy TDT on the same clips (12.53\%). Nine also have a lower CER (6.95\%). The one setting that fails on WER is $\alpha=0.8$ with no bonus. Any of the moderate settings in the grid, picked without looking at test data, would have given the same ranking. Only the size of the gain would differ. At $\beta=1.0$, for example, the full-set gap is 1.65 points and not 2.07.

Four settings were run on both the subset and the full set: the two greedy heads, and fused CTC with $\beta=1.0$ and $\beta=2.5$. The subset reads 0.08 to 0.24 points higher and keeps the order. It is representative, but not independent, because it is part of the full set.

\subsection{How Much Can Text Overlap Explain?}
\label{sec:overlap}
Ignoring case and punctuation, 1,296 of the 33,256 test clips (3.9\%) have a sentence that is also in the LM text. All of them come from the older corpora. The rates are 24.8\% for FOSD, 24.2\% for VIVOS and 81.9\% for FLEURS. The 22,189 clips from the added corpora have none.

WER on the other 31,960 clips has not been measured, but it can be bounded. Suppose fused CTC made no errors at all on the shared clips. If those clips hold a share $f$ of the words, its WER on the rest would be
\begin{equation}
E_{\mathrm{rest}} = \frac{E_{\mathrm{full}}}{1-f} .
\label{eq:rest}
\end{equation}
If the shared clips have average length, $f=3.9\%$ and this gives 10.80\%, still below the 12.45\% of greedy TDT on all clips. For the whole gap of 2.07 points to come from the shared clips, greedy TDT would need a WER of about 53\% on them. If they were twice as long as average, it would still need about 28\%. Exact overlap is thus unlikely to explain the ranking, though it may explain part of the gain. Near matches were not counted.

\subsection{The Cost on English Audio}
This cost is expected. The LM has seen no English text, so it gives English token sequences low scores. The result measures the size of a prior mismatch. It is not evidence against CTC with an LM in general. At $\alpha=0.5$ and $\beta=1.0$, English WER rises from 6.55\% to 16.15\%, and CER from 3.27\% to 11.52\%. English was not run at $\beta=2.5$, and no LM with English text was tried on this model. Either could shrink the loss.

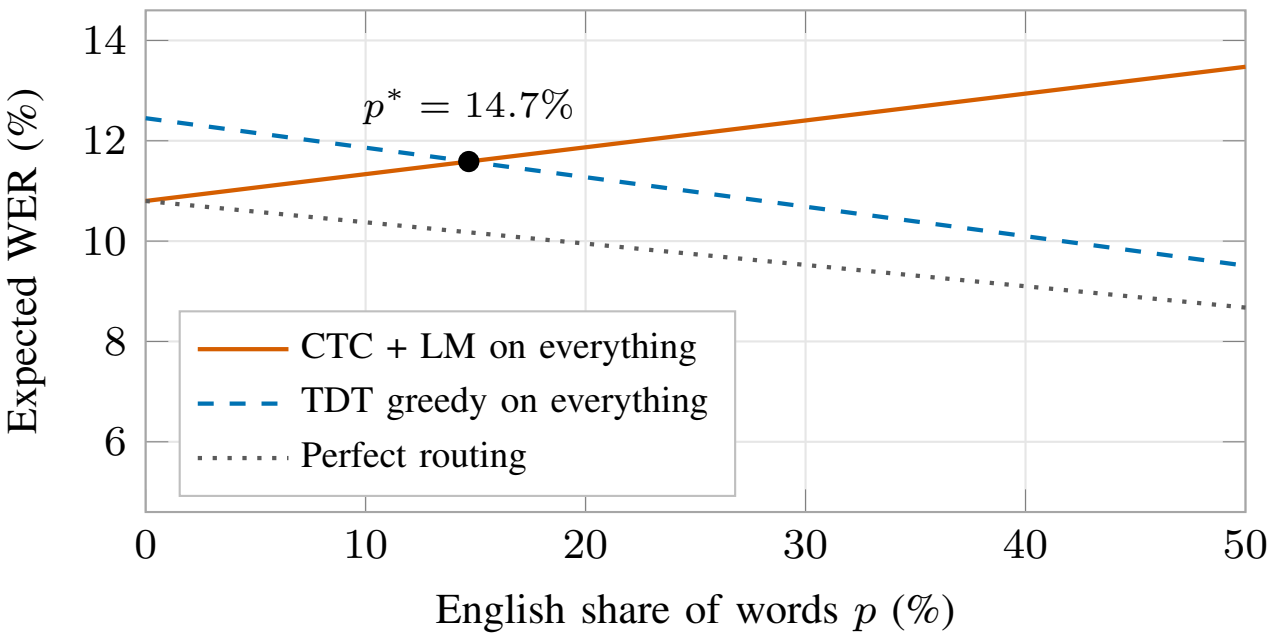
\begin{figure}[!t]
\centering
\begin{tikzpicture}
\begin{axis}[paperplot, height=4.9cm, xlabel={English share of words $p$ (\%)}, ylabel={Expected WER (\%)},
 xmin=0, xmax=50, ymin=4.6, ymax=14.6, legend pos=south west]
\addplot[cB, thick, domain=0:50, samples=2] {10.80*(1-x/100)+16.15*x/100};
\addlegendentry{CTC + LM on everything}
\addplot[cA, thick, dashed, domain=0:50, samples=2] {12.45*(1-x/100)+6.57*x/100};
\addlegendentry{TDT greedy on everything}
\addplot[cC, thick, dotted, domain=0:50, samples=2] {10.80*(1-x/100)+6.55*x/100};
\addlegendentry{Perfect routing}
\addplot[only marks, mark=*, black, mark size=1.8pt, forget plot] coordinates {(14.69,11.586)};
\node[font=\scriptsize, anchor=south] at (axis cs:14.69,11.95) {$p^{*}=14.7\%$};
\end{axis}
\end{tikzpicture}
\caption{Expected WER by language mix, computed from Table~\ref{tab:main} at $\beta=1.0$. These are calculated lines, not measurements on mixed audio.}
\label{fig:mix}
\end{figure}

This sets up a trade. Let $p$ be the share of reference words that are English, in traffic where each utterance is in one language. Let $G_V$ be the Vietnamese gain of fused CTC over greedy TDT, and $L_E$ its English loss. With no language routing, the fused path is better only if
\begin{equation}
p < p^{*} = \frac{G_V}{G_V + L_E} .
\label{eq:breakeven}
\end{equation}
At $\beta=1.0$, where both languages were measured, $G_V = 12.45-10.80 = 1.65$ and $L_E = 16.15-6.57 = 9.58$. This gives $p^{*}=14.7\%$. Fig.~\ref{fig:mix} plots the three policies. Above about 15\% English, greedy TDT is the safer single path.

The threshold moves with its inputs. If the English loss at $\beta=2.5$ were the same as at $\beta=1.0$, the larger Vietnamese gain of 2.07 points would give $p^{*}=17.8\%$. That loss was not measured.

Routing removes the trade but needs a language decision before decoding. Fig.~\ref{fig:mix} shows what a perfect decision would be worth. At 15\% English, it would cut WER from about 11.6\% to about 10.2\%. The router need not be perfect. Appendix~\ref{app:breakeven} derives how many mistakes it can make. Utterances that mix both languages fall outside this model.

\section{Discussion}
\label{sec:disc}
\subsection{Why the Heads Respond Differently}
Three explanations are open. Our data cannot separate them.

First, the TDT prediction network already models label history. The external n-gram then repeats a prior that is present. This is the double counting that density ratio and internal LM methods address \cite{mcdermott2020density,meng2020ilme}. The CTC head has no label history, so the same prior is new to it. If this is the cause, the $\gamma$ term in \eqref{eq:ilm} should help TDT.

Second, our LM holds no text that the prediction network has not seen. That network was trained from random weights on our transcripts, and the LM was built from a subset of them. This would limit TDT more than CTC.

Third, the TDT decoder gave the LM little room. It searched greedily and kept the LM out of the blank decision. An LM that can only swap tokens cannot directly recover a missed word.

Published numbers give a sense of scale. Grigoryan \textit{et al.} \cite{grigoryan2025beam} report relative WER gains for TDT of 4.3\% in domain and 11.7\% to 30.5\% on new domains. To match fused CTC here, TDT would need a gain of 16.6\%. A typical in-domain gain would not close the gap. A gain of the size seen on new domains could. A TDT run with beam search and blank-aware fusion might therefore change the ranking, and we make no claim about its outcome.

\subsection{Practical Reading}
Three habits follow from this case. First, test the auxiliary CTC head with an LM before discarding it. Second, sweep $\alpha$ and $\beta$ together, and extend $\beta$ until the error turns up. Third, watch CER next to WER. In our grid, a rising CER flagged bad settings that WER alone would have passed as a gain over greedy.

Our timings are for offline batches. A live agent has a tighter budget. The i-LAVA study \cite{purwar2025ilava} profiles each stage of a voice-to-voice pipeline, and suggests recognizing audio in chunks while the user is still speaking. Fused CTC should be timed in that setting before it is chosen for live use.

\section{Limitations and Future Work}
\label{sec:lim}
\textit{Unequal fusion.} CTC used beam search with two weights, and TDT used greedy search with one. This is not a test of the heads.

\textit{New heads.} Both heads were trained from random weights. A TDT head that keeps its pretrained prediction network may respond to an LM in another way.

\textit{Tuning on test data.} The grid used test clips. The ranking against greedy TDT holds for almost all weights we tried, but the 10.38\% figure is likely a little optimistic.

\textit{Text overlap.} Exact sentence overlap with the LM text is 3.9\% of the test clips. Section~\ref{sec:overlap} bounds its effect, but the WER on the remaining clips still has to be measured.

\textit{Statistics.} We report one training run and one checkpoint. The intervals are rough worst cases and leave out speaker effects. Paired bootstrap intervals \cite{bisani2004bootstrap} are needed. Blocking by speaker \cite{liu2019blockwise} would be better but needs speaker labels, which the manifests lack.

\textit{Incomplete grids.} The CTC grid is not a full factorial, and it has no beam search run without the LM. English was not tested at $\beta=2.5$.

\textit{Segmentation.} The test clips are already cut, so our WER leaves out errors from voice activity detection. A live system adds them. Kumar \textit{et al.} \cite{kumar2026window} show that some detectors are sensitive to window size, and that babble noise at low SNR hurts even a strong one.

\textit{Scope of the audio.} The Vietnamese test speech comes from native speakers, and no telephone audio was scored. Speech that mixes Vietnamese and English was not evaluated. Appendix~\ref{app:cs} only shows error examples.

Appendix~\ref{app:recipe} fixes the protocol for the missing tests. Appendix~\ref{app:evidence} rates the support for each claim.

\section{Conclusion}
We studied decoding for one hybrid TDT-CTC model adapted to Vietnamese. The main findings are:
\begin{itemize}
\item \textit{Fused CTC beats greedy TDT in this system.} WER is 10.38\% against 12.45\% on 33,256 clips. Ten of 11 fusion settings gave the same ranking on the subset.
\item \textit{The heads were not compared on equal terms.} TDT gained nothing from greedy fusion. Beam search with blank-aware fusion is untested.
\item \textit{The length bonus must be tuned with the LM weight.} At $\alpha=0.5$, it is worth 1.60 points of WER on the subset. Without it, CER can be worse than greedy.
\item \textit{A Vietnamese-only LM needs language routing.} Without it, fused CTC loses to greedy TDT once English passes about 15\% of words, by our calculation.
\end{itemize}
Greedy accuracy alone is a weak basis for choosing a decode head. The size of the gain should be confirmed on the 31,960 text-disjoint clips, with weights tuned on a validation set.

\bibliographystyle{IEEEtran}
\bibliography{refs}

\clearpage
\appendices

\begin{table*}[!t]
\caption{Claims, Evidence and Open Checks}
\label{tab:evidence}
\centering
\footnotesize
\begin{tabular}{@{}>{\raggedright\arraybackslash}p{4.3cm}>{\raggedright\arraybackslash}p{5.6cm}>{\raggedright\arraybackslash}p{2.4cm}>{\raggedright\arraybackslash}p{4.5cm}@{}}
\toprule
Claim & Evidence & Support & Open check \\
\midrule
Fused CTC beats greedy TDT on Vietnamese & 33,256 clips, one checkpoint. 10 of 11 settings agree on the subset. Overlap bound & Good for the ranking, open for the size & Text-disjoint WER, validation tuning, bootstrap \\\addlinespace[1.5pt]
CTC is the better head once both are fused & Beam search for CTC, greedy search for TDT & Not claimed & Same beam for TDT, with blank-aware fusion \\\addlinespace[1.5pt]
A length bonus is needed with the LM & Six bonus values at $\alpha=0.5$ on 3,000 clips, two confirmed on the full set & Good for direction, flat near the optimum & Validation tuning \\\addlinespace[1.5pt]
Low $\beta$ causes deletions & WER and CER diverge. CER/WER ratio rises & Indirect & Substitution, deletion and insertion counts \\\addlinespace[1.5pt]
A Vietnamese LM harms English & 5,220 clips, one setting & Good, and expected & Repeat at $\beta=2.5$ and with an LM that has English text \\\addlinespace[1.5pt]
Fused CTC loses above about 15\% English & Calculated from four measured WER values & Calculated & Test on real mixed traffic \\\addlinespace[1.5pt]
Full fine-tuning beats LoRA & Data, test set and method changed together & Not claimed & Train both on the same data and test on one set \\\addlinespace[1.5pt]
\bottomrule
\end{tabular}
\end{table*}

\section{Data Statistics}
\label{app:data}
Table~\ref{tab:corpora} lists the training sources of the second stage by clip count. The 95,129 Vietnamese clips outside the added group are the same ones used in the first training stage and for the main LM.

Table~\ref{tab:splits} compares the splits of the 318-hour corpus. Within each language, the splits match closely in length and level. A harder test split is thus unlikely to explain the high WER of the early 0.6B model. The two languages do differ. English clips are about three times longer and about 7 to 9~dB quieter by median RMS. The same analysis has not been repeated on the larger corpus.

Unseen words are rare in running text. In the Vietnamese test split, 5.67\% of word types but only 0.16\% of word tokens are absent from training. For English, the values are 9.69\% and 0.51\%.

\begin{table}[!t]
\caption{Training Clips by Source}
\label{tab:corpora}
\centering
\footnotesize
\setlength{\tabcolsep}{4pt}
\begin{tabular}{@{}llr@{}}
\toprule
Language & Source & Clips \\
\midrule
Vietnamese & Added: InfoRe-2, LSVSC, VietMed, Common Voice & 187,816 \\
 & VLSP/VinAI & 47,082 \\
 & FOSD & 22,080 \\
 & InfoRe-1 & 12,682 \\
 & VIVOS & 9,910 \\
 & FLEURS & 2,520 \\
 & VAIS1000 & 855 \\
English & People's Speech & 44,789 \\
\bottomrule
\end{tabular}
\end{table}

\begin{table}[!t]
\caption{Split Statistics of the 318-Hour Corpus}
\label{tab:splits}
\centering
\footnotesize
\setlength{\tabcolsep}{4pt}
\begin{tabular}{@{}lrrrrrr@{}}
\toprule
Split & Clips & Hours & \multicolumn{4}{c}{Median per clip} \\
\cmidrule(l){4-7}
 & & & Sec. & Words & SNR & RMS \\
\midrule
Train, VI & 95,129 & 147.8 & 4.9 & 16 & 33.5 & $-22.0$ \\
Val., VI & 5,555 & 8.6 & 4.9 & 16 & 31.8 & $-21.4$ \\
Test, VI & 11,067 & 17.1 & 4.9 & 16 & 33.7 & $-22.5$ \\
Train, EN & 44,789 & 170.1 & 14.7 & 39 & 24.1 & $-29.9$ \\
Val., EN & 2,646 & 10.0 & 14.8 & 39 & 23.9 & $-30.8$ \\
Test, EN & 5,220 & 19.9 & 14.7 & 39 & 23.9 & $-29.7$ \\
\bottomrule
\multicolumn{7}{@{}p{8.2cm}@{}}{\scriptsize SNR (estimated, dB) and RMS (dBFS) use 200 sampled clips per row. The SNR estimate is relative and not calibrated.}
\end{tabular}
\end{table}

\section{Learning Curve of the First Stage}
\label{app:train}
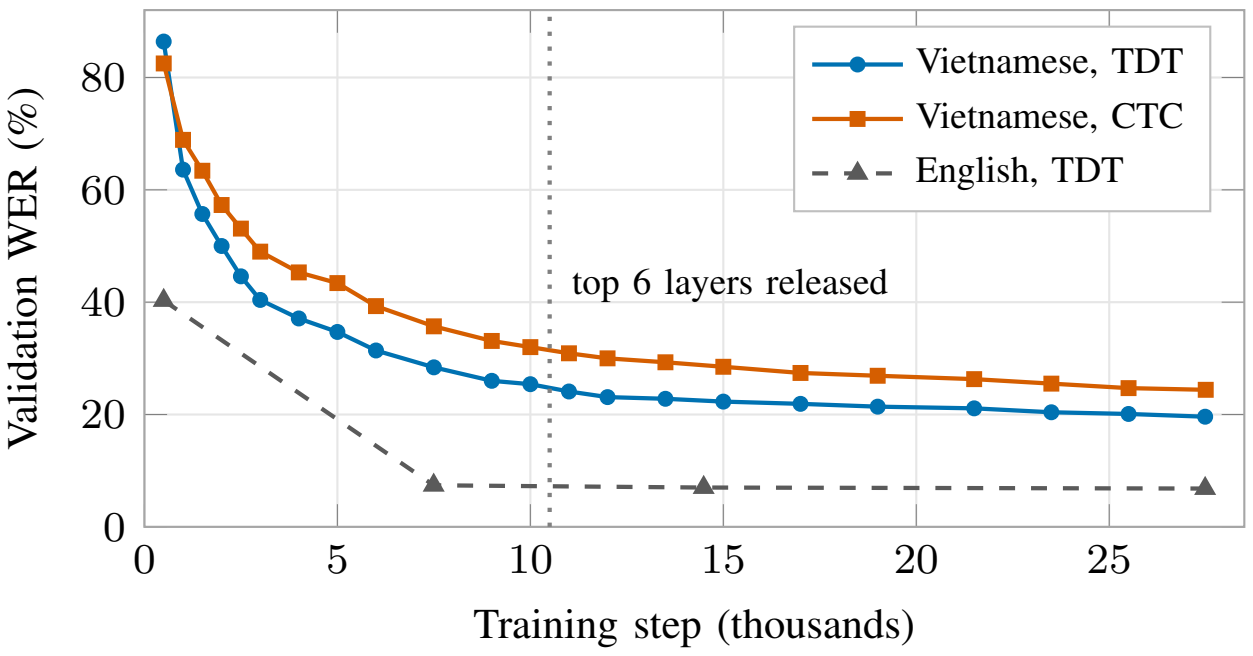
\begin{figure}[!t]
\centering
\begin{tikzpicture}
\begin{axis}[paperplot, height=5.0cm, xlabel={Training step (thousands)}, ylabel={Validation WER (\%)},
 xmin=0, xmax=28.5, ymin=0, ymax=92, legend pos=north east]
\addplot[cA, thick, mark=*, mark size=1.1pt] coordinates {(0.499,86.4)(1.0,63.6)(1.5,55.7)(2.0,50.0)(2.5,44.6)(3.0,40.4)(4.0,37.1)(5.0,34.7)(6.0,31.4)(7.5,28.4)(9.0,26.0)(10.0,25.4)(11.0,24.1)(12.0,23.1)(13.5,22.8)(15.0,22.3)(17.0,21.9)(19.0,21.4)(21.5,21.1)(23.5,20.4)(25.5,20.1)(27.485,19.61)};
\addlegendentry{Vietnamese, TDT}
\addplot[cB, thick, mark=square*, mark size=1.1pt] coordinates {(0.5,82.5)(1.0,68.9)(1.5,63.4)(2.0,57.3)(2.5,53.1)(3.0,49.0)(4.0,45.3)(5.0,43.4)(6.0,39.3)(7.5,35.7)(9.0,33.1)(10.0,32.0)(11.0,30.9)(12.0,30.0)(13.5,29.3)(15.0,28.5)(17.0,27.4)(19.0,26.9)(21.5,26.3)(23.5,25.5)(25.5,24.7)(27.5,24.4)};
\addlegendentry{Vietnamese, CTC}
\addplot[cC, thick, dashed, mark=triangle*, mark options={solid}, mark size=1.6pt] coordinates {(0.499,40.3)(7.495,7.4)(14.491,7.0)(27.485,6.82)};
\addlegendentry{English, TDT}
\addplot[black!50, dotted, thick, forget plot] coordinates {(10.5,0)(10.5,92)};
\node[font=\scriptsize, anchor=west] at (axis cs:10.6,43) {top 6 layers released};
\end{axis}
\end{tikzpicture}
\caption{Greedy validation WER in the LoRA stage. Vietnamese curves were read from the logged plot and are accurate to about one point. The English points are logged values.}
\label{fig:curve}
\end{figure}

Fig.~\ref{fig:curve} shows validation WER during the LoRA stage. The TDT head stays ahead of the CTC head for almost the whole run. At the last point, Vietnamese WER is 19.6\% for TDT and 24.4\% for CTC. English WER falls from 40.3\% to 7.4\% by step 7,495 and ends at 6.82\%. The high start fits heads that must learn English again.

Vietnamese gains slow down well before the end. They do not jump when the top six encoder layers are released at step 10,500. In the second stage, the logged validation WER ended at 11.68\% for TDT and 14.42\% for CTC. The best checkpoints reached 11.58\% for TDT. The order of the heads under greedy decoding is thus the same in both stages. Scored offline on the 16,545 validation clips, the final checkpoint gives 12.33\% for greedy TDT. We have not traced the gap between the logged and the offline score. The final checkpoint has not been run with the LM.

\section{Language Model Builds}
\label{app:lm}
Table~\ref{tab:lmbuild} lists the LMs we built. All are 5-grams without pruning and share the acoustic model's tokenizer. An LM must be rebuilt if the tokenizer changes. Only the first LM was used with the 1.1B model.

The three were compared on the earlier 0.6B CTC model, whose greedy WER is 63.29\%. The Wikipedia corpus is about 190 times larger than the transcripts, and it scored 1.42 points better. This ranks LMs for a weak model with $\beta$ held at 0.5. It may not carry over.

\begin{table}[!t]
\caption{Language Models and Their WER With the 0.6B CTC Model}
\label{tab:lmbuild}
\centering
\footnotesize
\setlength{\tabcolsep}{4pt}
\begin{tabular}{@{}lrlc@{}}
\toprule
Training text & Lines & Size & WER (\%) \\
\midrule
Transcripts (main LM) & 95,129 & 2.79M tokens & 52.28 \\
Wikipedia (VI, EN) + transcripts & 13,137,260 & 530.6M tokens & 50.86 \\
Conversational + English & 1,689,489 & 36.0M words & 51.11 \\
\bottomrule
\multicolumn{4}{@{}p{8.2cm}@{}}{\scriptsize Earlier test set, 11,067 Vietnamese clips, of which 11.7\% share a sentence with the first LM. Beam 16, $\alpha=0.3$, $\beta=0.5$.}
\end{tabular}
\end{table}

\section{Derivation of the Break-Even Rule}
\label{app:breakeven}
Pooled WER is total errors divided by total reference words. If a share $p$ of the words is English, the pooled WER of a system with Vietnamese error $V$ and English error $E$ is
\begin{equation}
W(p) = (1-p)\,V + p\,E .
\end{equation}
Let greedy TDT have errors $V_g, E_g$ and fused CTC have $V_f, E_f$. With $G_V = V_g - V_f$ and $L_E = E_f - E_g$,
\begin{equation}
W_g(p) - W_f(p) = (1-p)\,G_V - p\,L_E .
\end{equation}
Setting this to zero gives \eqref{eq:breakeven}.

The same steps show how good a language router must be. Suppose a router sends each language to its better path, but errs on a share $e$ of the words in both languages. Assume that its errors are unrelated to how hard an utterance is. Routing then beats greedy TDT on all audio when
\begin{equation}
e < e^{*} = \frac{(1-p)\,G_V}{(1-p)\,G_V + p\,L_E} .
\label{eq:router}
\end{equation}
Table~\ref{tab:router} evaluates this at $\beta=1.0$, with greedy TDT as the English path. At 30\% English, the router may be wrong on up to 28.7\% of words and still break even. A modest language detector may thus be enough. This is a calculation and was not tested with a real detector.

\begin{table}[!t]
\caption{Highest Router Error That Still Beats Greedy TDT}
\label{tab:router}
\centering
\footnotesize
\begin{tabular}{@{}lcccc@{}}
\toprule
English share $p$ & 10\% & 20\% & 30\% & 50\% \\
\midrule
Router error limit $e^{*}$ & 60.8\% & 40.8\% & 28.7\% & 14.7\% \\
\bottomrule
\end{tabular}
\end{table}

\section{Code-Switching Error Examples}
\label{app:cs}
We searched the Vietnamese test and validation sets for utterances with English words that never occur in the Vietnamese training text. This gave only 21 clips. We do not report scores by path, because the sample cannot support them.

We looked at the errors by hand. The model tends to spell English words as Vietnamese syllables. It wrote \textit{Facebook} as ``ph\^ay b\'uc'', \textit{follow} as ``pho l\^au'' and \textit{happy new year} as ``h\'at pin di''. Some of this is a spelling convention, since a speaker may use a Vietnamese pronunciation. A proper test needs a few hundred labelled clips and a fixed spelling policy.

\section{How Strong Is Each Claim?}
\label{app:evidence}
Table~\ref{tab:evidence} maps the main claims to their evidence.

\section{Settings and Protocol for the Missing Tests}
\label{app:recipe}
The 10.38\% result uses the CTC head at step 17,349, beam 8, batch size 32, the transcript LM, $\alpha=0.5$ and $\beta=2.5$. We fix the following plan before seeing any new result:
\begin{enumerate}
\item \textit{Model.} Run every path again on the final checkpoint, and store the output of each clip.
\item \textit{Tuning.} Tune both heads on 3,000 clips from the validation split, with beam 8.
\item \textit{CTC grid.} $\alpha$ from 0.2 to 0.8 in steps of 0.1 and $\beta$ from 0 to 3.5 in steps of 0.5. Add one run with $\alpha=\beta=0$ to isolate the beam.
\item \textit{TDT grid.} The same weights in a beam search with blank-aware fusion \cite{grigoryan2025beam}, first with $\gamma=0$, then with $\gamma$ of 0.1, 0.2 and 0.3.
\item \textit{Test.} Run each chosen setting once on both test sets, and report WER on the 31,960 text-disjoint clips.
\item \textit{Error types.} Count substitutions, deletions and insertions for greedy CTC and for $\alpha=0.5$ with $\beta=0$ and $\beta=2.5$.
\item \textit{Intervals.} Use a paired bootstrap over clips with 10,000 draws.
\end{enumerate}
The ranking in the title stands only if fused CTC beats greedy TDT on the text-disjoint clips and the 95\% interval excludes zero. The deletion account stands only if deletions rise from greedy to $\beta=0$ and fall again at $\beta=2.5$.

\section{Which Results Were Left Out}
\label{app:excluded}
A result had to meet three conditions to be reported. The run had finished, or its checkpoint was scored later from a saved file. A full log existed, with the model, test set, clip counts, WER and CER.

Three groups of results did not qualify. A follow-on run with more data ended in an error. Scores of commercial and open systems were measured on the earlier test set, so they cannot be ranked against our final model. Live phone calls suggested that English spoken by Vietnamese speakers is a weak point, but the calls were not scored.

\end{document}